\documentclass{article}
  \usepackage[letterpaper,textwidth=5.5in,textheight=9in,top=1in,headheight=12pt,headsep=25pt,footskip=30pt]{geometry}
  \usepackage{times}
  \usepackage[numbers,sort&compress]{natbib}
\usepackage[utf8]{inputenc}
\usepackage[T1]{fontenc}
\usepackage{hyperref}
\hypersetup{pdftitle={Prompt Optimization for Decision Models},
  pdfauthor={Benjamin Jacob Bodner}}
\usepackage{url}
\usepackage{xurl}
\usepackage{booktabs}
\usepackage{amsfonts,amssymb,amsmath}
\usepackage{microtype}
\usepackage{xcolor}
\usepackage{graphicx}
\usepackage{capt-of}
\usepackage{multirow}
\usepackage{float}
\usepackage{enumitem}
\setlist{nosep,leftmargin=*}

\definecolor{oiOrange}{HTML}{E69F00}
\definecolor{oiGreen}{HTML}{009E73}
\definecolor{oiBlue}{HTML}{0072B2}
\definecolor{oiVerm}{HTML}{D55E00}

\newcommand{\coderepo}{\url{https://github.com/BjBodner/decision-model-prompt-optimizers}}

\title{Prompt Optimization for Decision Models}

\date{}
\author{Benjamin Jacob Bodner\\
Independent Researcher\\
\texttt{benjybodner@gmail.com}}

\begin{document}
\maketitle
\vspace{-1.2em}
\begin{center}
\includegraphics[width=\linewidth, alt={Two panels. Left: held-out accuracy gain over option names per dataset for six
prompt optimizers and the one-line descriptions they start from. The best optimizer gains 19.4 points on MetaTool,
8.4 on MTOP, 7.4 on Banking77, 5.6 on MASSIVE and 3.5 on CLINC150. MIPROv2 sits on the one-line descriptions
everywhere. Right: mean gain over the five datasets as bars: ReAPO 8.8, FAPO 7.2, TextGrad 5.4, Trace 5.2, GEPA 4.8,
MIPROv2 3.5, one-line descriptions 3.5. Colour shows which fields each optimizer may edit.}]{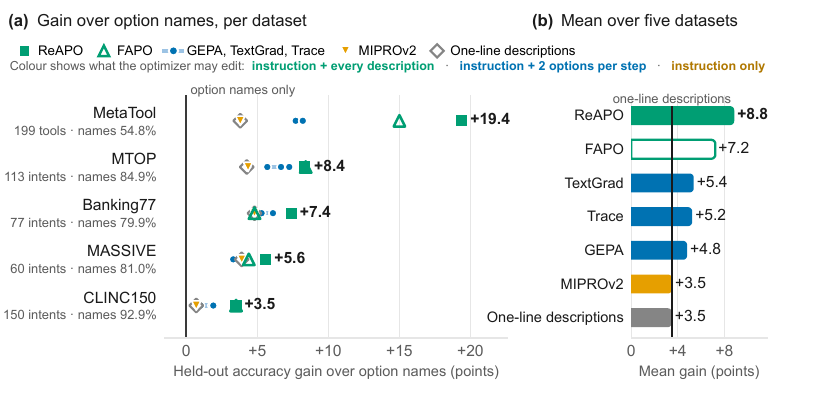}
\captionof{figure}{\textbf{Prompt optimizers that may rewrite every option description gain most over option names.}
Held-out accuracy, Jev~1.14, one run per optimizer, all starting from the same one-line descriptions (grey diamond).
Green: ReAPO (filled) and FAPO (hollow), which may edit the instruction and every description; blue: GEPA, TextGrad
and Trace, run with the instruction and two options editable per step; orange: MIPROv2, instruction only.
(a)~Per dataset; the label is the best optimizer's gain. (b)~Mean over five datasets; the line marks the one-line
descriptions. Gains over the start with CIs: Figure~\ref{fig:gain}; tests: Table~\ref{tab:tests}.}
\label{fig:main}
\end{center}
\suppressfloats[t]

\begin{abstract}
Decision models are LLM APIs that take a list of options, each a name and a short description, and return a
probability for every option. With the model fixed, the option texts are what a user can change. We show how to adapt
open prompt optimizers to this setting and what to expect from them. Each option description becomes its own
optimizable field, the decision model becomes the metric, feedback names the chosen and the correct option, text
rules are checked in code, and all methods share the same data, splits and decision-model budget. Under this setup we
run six optimizers (MIPROv2, GEPA, TextGrad, Trace/OptoPrime, ReAPO and FAPO) on five intent and tool-selection
datasets with 60 to 199 options, using Jev~1.14, and four more on Banking77. Writing one sentence per option gains
$+3.5$ points over the bare names. On top of that, pooled over 5,035 held-out items, the optimizers add from $+0.02$
(MIPROv2, which edits only the instruction) to $+5.3$ points (ReAPO). The two agentic optimizers, which may rewrite
every description, gain most; the library optimizers, run with two options editable per step, add $+1.3$ to $+1.9$.
Gains are largest on MetaTool (199 overlapping tools; up to $+15.6$), hold on fresh test sets where measured, and
carry over to two other decision models. On Banking77, none of the four extra optimizers beats the one-line start on
fresh items. We release the adapters, a setup checklist and every per-item score file at \coderepo.
\end{abstract}

\begin{figure}[t!]
\centering
\includegraphics[width=\linewidth, alt={Four panels. A: data splits: 500 training items the optimizer reads, 300
validation items used only as accuracy to accept or select candidates, and held-out and fresh test sets of 1,000
items each, never used while optimizing. B: the fields of a decision request: the instruction (editable, at most 150
words) and each option's fixed name and editable description (at most 30 words), sent to the decision model, which
returns a probability for every option; a table shows that MIPROv2 edits the instruction only, GEPA, TextGrad and
Trace the instruction plus two options per step, and ReAPO and FAPO the instruction and all options. C: the search
loop: propose new text from training errors, a rule check, and each optimizer's acceptance test, with the stopping
budgets. D: a real held-out MetaTool request about cryptocurrency market data, misrouted to blockatlas with the
one-line descriptions and routed to FinanceTool after ReAPO's rewrite.}]{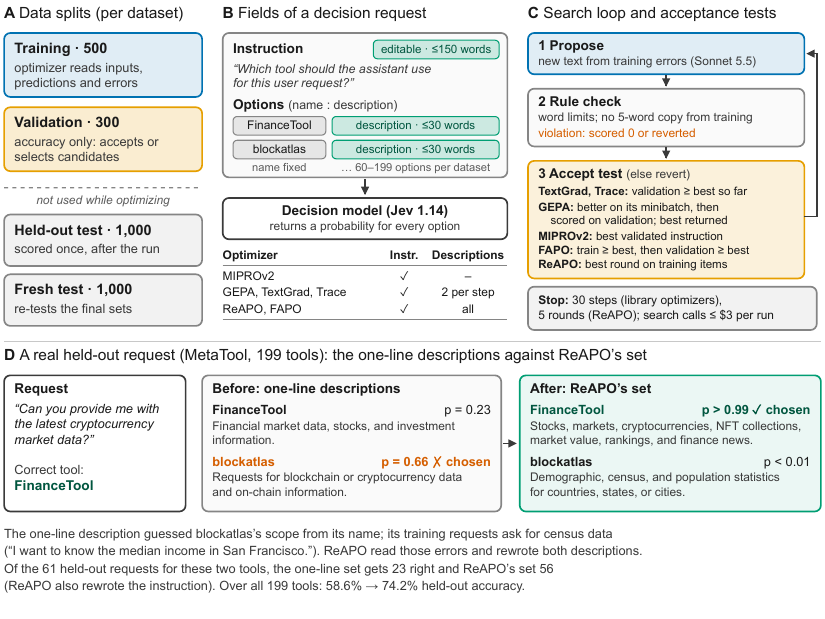}
\caption{\textbf{The setup shared by every optimizer.} (A)~Splits: the optimizer reads the training items and sees
validation items only as accuracy; test items are never used while optimizing (MTOP held-out: 1,035 items).
(B)~The fields of a decision request and who edits which. (C)~The search loop with the rule check and each
optimizer's acceptance test (\S\ref{sec:adapt}). (D)~A held-out MetaTool request. The one-line description of
\texttt{blockatlas} guessed its scope from the name; its training requests ask for census statistics. Of the 61
held-out requests whose gold tool is one of these two, the one-line set routes 23 correctly and ReAPO's set 56
(ReAPO also rewrote the instruction).}
\label{fig:setup}
\end{figure}

\section{Introduction}
\label{sec:intro}

A growing class of LLM APIs answers one question: which of these options does the input belong to? Jev, Gemini
Decision~1, Microsoft Decision, Cloudflare Clef and OpenAI Decisions all take an instruction plus a list of
\texttt{name:\,description} options and return a full probability vector over the options
\citep{typesafe2026jev,google2026decisions,microsoft2026decision,cloudflare2026clef,openai2026decisions}. We call
these \emph{decision models}. They route intents \citep{arora2024intent}, pick tools \citep{qin2024toolllm} and
label short texts. With the model fixed, the instruction and the option descriptions are what a user can change.
Decision models are also fast to score (one pass over Banking77's 3,080 test requests costs about \$0.24 on Jev at
list prices, our estimate), so an optimizer can afford many evaluations.

Prompt optimizers are the obvious tool, but they were built for one prompt and one output. A decision request is
different in three ways. It has one text field per option, 60 to 199 of them in our datasets, so ``the prompt'' is a
set of fields, most of which a given error never touches. The model's output is a probability over options, not text
to grade. And the errors concentrate in a few confusable pairs of options, so useful feedback must say which option
was chosen and which was right. Each optimizer therefore needs an adapter, and the choices in that adapter (which
fields are editable, what feedback is shown, how candidates are accepted, what the text rules are and how they are
enforced) decide much of what the optimizer can do.

This paper gives such a setup for six open optimizers and reports what they achieve under it. Its message for
practitioners is simple: \emph{describe your options, and optimize the descriptions, not only the instruction}.

\textbf{Contributions.}
\begin{enumerate}
  \item \textbf{A recipe for adapting prompt optimizers to decision models} (\S\ref{sec:adapt}): how to expose the
  instruction and every option description as fields, wrap the decision model as the metric, write per-item
  feedback, choose which fields a step may edit, enforce text rules, and share data and budgets. It ends in a
  checklist. The adapters for ten optimizers are released at \coderepo.
  \item \textbf{A comparison under that setup}: six optimizers on five datasets and four more on Banking77, all from
  the same one-line descriptions, data and decision-model budget, scored on held-out and fresh test sets and
  transferred to two other decision models (\S\ref{sec:results}).
  \item \textbf{Practical findings}: describing the options matters more than editing the instruction; optimizers
  that may rewrite every option gain most; gains concentrate where many options overlap; and on a saturated dataset
  most optimizers do not beat a good one-line start on fresh items.
\end{enumerate}

\textbf{Where these runs come from.} The runs were collected, under pre-registered protocols, as baselines in a larger
study of a description-writing agent of our own, which we do not report here. Their configurations were frozen before
any test scoring. The comparisons among the optimizers and against their common start are new analyses of the saved
per-item scores, so every test in this paper is exploratory.

\section{Related work}
\label{sec:related}

\textbf{Prompt optimizers.} Instruction induction had LLMs write prompts from examples
\citep{honovich2023instruction}. APE \citep{zhou2023ape} and optimization by prompting \citep{yang2024opro} turned
this into a search, later extended with textual ``gradients'' and beam search \citep{pryzant2023protegi}, meta-prompts
\citep{ye2024pe2}, planning \citep{wang2024promptagent}, evolutionary search
\citep{guo2024evoprompt,fernando2024promptbreeder} and program search \citep{schnabel2024sammo}. StraGo targets
prompt drift, edits that break previously correct cases \citep{wu2024strago}, and the choice of exemplars can matter
more than the instruction \citep{wan2024teach}. DSPy \citep{khattab2024dspy} and MIPROv2 \citep{opsahlong2024mipro}
tune the instructions and demonstrations of LM programs; TextGrad \citep{yuksekgonul2025textgrad} and Trace/OptoPrime
\citep{cheng2024trace} propagate textual feedback through computation graphs; GEPA \citep{agrawal2026gepa} evolves
prompts by reflecting on traces, with Pareto selection. \citet{ramnath2025survey} survey the area. In most of these a
fixed search loop decides what to try next, and the LLM proposes text.

\textbf{Agentic optimizers.} A recent line hands the search itself to an LLM agent that decides what to evaluate,
inspect and edit. ReAPO wraps a ReAct loop \citep{yao2023react} around evaluation and reflection tools
\citep{dumitrescu2026reapo}. FAPO has Claude Code evaluate a multi-step pipeline, attribute failures to steps, and
propose scoped prompt or structure changes \citep{kassianik2026fapo}. SPEAR gives the agent a Python tool for error
analysis and rolls back regressions \citep{lu2026spear}; ReASearch applies one agent with persistent memory to
prompts, programs and ML workflows \citep{li2026reasearch}; RLMOpt runs a recursive-LM agent \citep{zhang2025rlm}
under a no-regression harness \citep{satheesha2026rlmopt}. Coding agents also optimize harness code
\citep{lee2026metaharness}, tool descriptions \citep{ravichandran2026atat}, distilled rules \citep{singh2026casd} and
skills \citep{yang2026skillopt}.

\textbf{Descriptions of intents, labels and tools.} Natural-language intent descriptions help classify intents
zero-shot, both with LLMs \citep{hong2024intentdesc} and with sentence embeddings \citep{hu2024descaug}, and training
on label descriptions improves zero-shot text classification \citep{gao2023labeldesc}. Label names and definitions
have been refined for zero- and few-shot classification \citep{park2024labelname,rehmat2026definition}, and dataless
classifiers have been made robust to the choice of label description \citep{chu2021dataless}. Schema descriptions
drive task-oriented dialogue and state tracking \citep{rastogi2020sgd,lee2022sgdx,zhao2022d3st}. Tool documentation
alone can enable zero-shot tool use \citep{hsieh2023tooldoc}, rewriting it improves tool selection
\citep{qu2025draft,yuan2024easytool,guo2026tracefree,hasan2026mcpsmells} and tool use \citep{fang2025play2prompt},
and edits to descriptions alone can swing which tool is chosen \citep{faghih2025tooldesc}.

\textbf{Error-driven description editing.} \citet{dev2026acl} refine class descriptions for LLM classifiers with
multiple agents driven by errors; \citet{ergo2026} turn classification errors into rules in the prompt;
\citet{pairwise2026} retrieve confusable label pairs and generate rules that separate them. AvaTaR improves
tool-using agents by contrasting successful and failed cases \citep{wu2024avatar}. \citet{singlerewrite2026} find that
a single rewrite suffices for production skill descriptions, and JTPRO optimizes tool descriptions jointly with the
prompt \citep{jtpro2026}. Confusion-aware rubric optimization \citep{caro2026} and separate false-positive and
false-negative gradients \citep{apocf2025} bring error structure into prompt optimization. These methods are built
for descriptions; we ask instead how far general-purpose optimizers get when they are adapted to them.

\textbf{Decision models, label names and option order.} Typed decision models tend to follow the option name rather
than the definition bound to it \citep{sun2026defswap,azizi2026rendering}, and LLM annotators weigh label names,
definitions and demonstrations unevenly \citep{mishra2026adherence}; even the labels of in-context demonstrations
matter less than their format and inputs \citep{min2022rethinking}. Choice models are also sensitive to option order
\citep{zheng2024mcq,pezeshkpour2024order}: the third-party Decision Model Benchmark finds that 13\% of Jev's answers
change across repeated calls with permuted option order, against 37\% for gpt-5.4-mini \citep{dmb2026}. We shuffle
option order per query. Because these models return probabilities, we report the multi-class Brier score
\citep{brier1950}, $\sum_k (p_k - \mathbb{1}[k=y])^2$, which ranges from 0 to 2, beside accuracy
\citep{zhao2021calibrate,zhou2024batchcal}.

\section{Adapting prompt optimizers to decision models}
\label{sec:adapt}

A decision model returns $p(k \mid x, I, \{(k, d_k)\}_{k=1}^{K})$ for an input $x$, an instruction $I$ and $K$
options with names $k$ and descriptions $d_k$. The optimizer's parameters are $I$ and $d_1,\dots,d_K$; the names stay
fixed, because they are usually identifiers the application relies on. The optimizer LLM proposes new text and the
decision model scores it. Every adapter we wrote makes the same eight choices (Figure~\ref{fig:setup}).

\textbf{1. The decision model is the program; accuracy is the metric.} The adapter turns a candidate into a decision
request, calls the model, and takes the arg-max option as the prediction. Each item scores 1 if the prediction is
the gold option and 0 otherwise; the mean is accuracy, which every library can use as its metric unchanged. Option
order is shuffled per item with a seed fixed by the item, so a candidate is never rewarded for an order effect and
identical requests can be served from a disk cache. Refusals are recorded as errors, not retried.

\textbf{2. One field per option.} Libraries that optimize named components or variables get one per option plus one
for the instruction: GEPA's components, TextGrad's \texttt{Variable}s, Trace's parameters. Libraries that evolve a
single prompt string (ProTeGi, EvoPrompt, SAMMO) and agents that edit files (FAPO) get the whole candidate packed as
one document, an \texttt{INSTRUCTION:} line followed by one \texttt{name: description} line per option, and the
adapter parses it strictly: a document that drops or renames an option is rejected, because a silent fallback to the
old text would spread through crossover. ReAPO edits two files, the instruction and the list of option lines.

\textbf{3. Feedback names the chosen and the correct option.} For each misrouted training item the optimizer sees the
request, the option the model chose with its description, the correct option with its description, and
$p(\text{correct})$. For per-field optimizers, an item is shown only to the fields it involves: the instruction, its
gold option and its chosen option. This is what makes the feedback actionable for a description: it says which
neighbour the option lost to.

\textbf{4. Choose which fields a step may edit.} With 60 to 199 fields, a round-robin schedule visits each option
about once in 30 steps, and most visits land on options with no errors. We therefore let each step of GEPA, TextGrad
and Trace edit the instruction plus the $K{=}2$ options carrying most errors on its minibatch (each error counts for
its gold and its chosen option); GEPA edits the instruction alone on every fourth proposal. This is a setting, and it
limits how many options a 30-step run can reach (\S\ref{sec:breadth}). The agentic optimizers decide for themselves
and may change every option at once; MIPROv2 is run on the instruction only, as an instruction-optimization
reference.

\textbf{5. Minibatches must contain errors.} At 85--93\% accuracy, GEPA's default minibatch of three requests usually
holds no error, and the reflection then has nothing to work with. We use 20-request minibatches for GEPA, TextGrad and
Trace.

\textbf{6. Text rules, in code.} Descriptions are at most 30 words and the instruction at most 150; no text may copy
five consecutive words of a training request; no text may list example requests. The first two are checked in code on
every candidate. Only text the optimizer changed is checked: two one-line descriptions happen to share five words
with a training request, and checking unchanged text zeroed every GEPA candidate in a trial run. The no-example rule
is stated in each optimizer's prompt. What happens to a violation depends on the library: whole-candidate methods
(GEPA, MIPROv2, ReAPO, FAPO) score the candidate 0; per-field methods (TextGrad, Trace) revert the offending field;
whole-document methods in the Banking77 batch get one repair request that names the violation before scoring 0.

\textbf{7. Selection uses validation accuracy only; test items never reach the optimizer.} Each optimizer reads the
500 training items with their predictions and errors, and sees the 300 validation items only as accuracy, through its
own acceptance or selection rule (Figure~\ref{fig:setup}C). Held-out and fresh items are never in the optimizer's
workspace. ReAPO, as released, keeps its best training round and uses no validation set.

\textbf{8. A shared decision-model budget, enforced in the scorer.} Every run may spend at most \$3 on decision-model
calls during search; the scorer refuses calls past the cap and the library's stop callback ends the run. Held-out and
fresh scoring are outside the cap. Optimizer-LLM budgets follow each method's own design (Table~\ref{tab:budget}).

\begin{table}[t]
\centering\small
\caption{\textbf{How each optimizer was wired} (details: Appendix~\ref{app:fw}). Step: one proposal. Accept: what
a candidate must pass to be kept or returned. All share the one-line start, 500 training and 300 validation items, the
text rules and the \$3 decision-model search cap.}
\label{tab:wiring}
\footnotesize\setlength{\tabcolsep}{3pt}
\begin{tabular}{p{1.55cm}p{3.0cm}p{3.6cm}p{4.2cm}}
\toprule
Method & Fields per step & Search & Accept \\
\midrule
MIPROv2 & instruction & 10 candidates, 30 Bayesian trials on 35-item minibatches & best validated instruction \\
GEPA & instruction + 2 options (instruction alone every 4th) & 30 proposals, 20-item minibatches & better on its minibatch, then scored on validation; Pareto; best on validation returned \\
TextGrad & instruction + 2 options & 30 steps, 20-item minibatches & validation accuracy $\ge$ best so far, else revert \\
Trace & instruction + 2 options & 30 steps, 20-item minibatches & validation accuracy $\ge$ best so far, else revert \\
ReAPO & instruction + every option & ReAct agent, 5 rounds & best round on the training items \\
FAPO & instruction + every option & Claude Code agent with subagents & training $\ge$ best, then validation; best on validation \\
\bottomrule
\end{tabular}
\end{table}

\textbf{Checklist.} Before running a prompt optimizer on a decision model:
\begin{enumerate}
  \item Expose the instruction and every option description as separate fields; keep the names fixed.
  \item Wrap the decision model as the metric: arg-max prediction, per-item 0/1 score, option order shuffled per item
  with a fixed seed, a disk cache, and refusals logged.
  \item Write per-item feedback that names the chosen and the correct option with their descriptions and the
  probability of the correct one; route it to the fields the item involves.
  \item Decide which fields a step may edit, and check after a trial run how many options the run actually changed.
  \item Size minibatches so that most contain errors at the starting accuracy.
  \item Enforce the text rules in code on changed text only, and decide whether a violation scores zero, reverts the
  field, or gets one repair.
  \item Split once, before any run: training items the optimizer reads, validation items it sees only as accuracy, and
  held-out and fresh test sets it never sees.
  \item Cap decision-model spend per run inside the scorer and report optimizer-LLM spend separately.
  \item Start every optimizer from the same descriptions, and keep a names-only and a start-only score as references.
  \item Score the final sets once on held-out items, and re-test them on a fresh set frozen before scoring.
\end{enumerate}

\textbf{Code.} We release, at \coderepo, the adapters for the four library optimizers (GEPA, TextGrad, Trace,
MIPROv2) and for ProTeGi (re-implemented), EvoPrompt, SAMMO, GEPA's 2026 configuration, ReAPO and FAPO; the shared
scorer and rule checker; the split files (item ids, gold labels and seeds) with a script that rebuilds the item texts
from the public datasets; every per-item score file for the five main datasets; and the scripts that produce the tables
and figures. Each adapter has a dry-run mode with a random scorer and a stub writer, so it can be tested without API
calls; for ReAPO and FAPO, whose loops run inside Claude Code, the dry run covers the adapter, the scorer and the
generated project, not the loop itself.

\section{Experimental setup}
\label{sec:setup}

\textbf{Decision models.} Jev~1.14, reached through OpenRouter \citep{openrouter} with the model version pinned, is the
decision model for every optimization run. Gemini Decision~1 and Perplexity's \texttt{pplx-decider-v1.3} score the
final sets unchanged, as a transfer test (\S\ref{sec:transfer}). Every optimizer uses the same optimizer LLM, Claude
Sonnet~5.5 (\texttt{claude-sonnet-5-5}), called through headless Claude Code~2.1.333; the stream logs of ReAPO and
FAPO record the model id, while the four library optimizers log only the alias ``sonnet''.

\textbf{Datasets} (Table~\ref{tab:data}, Appendix~\ref{app:data}). Three intent benchmarks: MTOP \citep{li2021mtop}
(113 intents), Banking77 \citep{casanueva2020banking77} (77) and CLINC150, in-scope intents only
\citep{larson2019clinc} (150); MASSIVE en-US \citep{fitzgerald2023massive} (60 intents); and MetaTool tool selection
\citep{huang2024metatool} (199 tools). We score every MetaTool request against all 199 tools, which is harder than the
benchmark's own subtasks with short candidate lists, so accuracies are not comparable with published results; many
tools overlap (\texttt{ResearchHelper} and \texttt{ResearchFinder}, \texttt{TripTool} and \texttt{TripAdviceTool}).
MetaTool's queries were generated from its official tool descriptions, so we start every method from one-line
descriptions instead. We also ran LEDGAR contract provisions \citep{tuggener2020ledgar,chalkidis2022lexglue}, whose
labels are section headings, and excluded it after its results were in (\S\ref{sec:discussion},
Appendix~\ref{app:ledgar}).

\textbf{Splits.} Each dataset is split once, before any run (Figure~\ref{fig:setup}A): 500 training and 300
validation items from an optimization pool, and held-out (1,000; MTOP 1,035) and fresh (1,000) test sets from the
test split, disjoint and frozen before any scoring. Fresh sets were scored only after a held-out pass, under a
pre-registered cost rule, so not every method has a fresh score.

\textbf{References.} \emph{Names only}, and the \emph{one-line descriptions}: one sentence per option, written once by
Claude Sonnet from the names (on MTOP and Banking77 also from three labelled requests per intent). Every optimizer
starts from the one-line descriptions and the base instruction, ``Which intent does this user request express?''
(MetaTool: ``Which tool should the assistant use for this user request?'').

\textbf{Statistics.} Following \citet{dror2018hitchhiker} and \citet{card2020power}, tests are exact two-sided
McNemar tests on paired per-item correctness \citep{mcnemar1947,dietterich1998tests}, Holm-corrected within each
family \citep{holm1979}. CIs come from a paired bootstrap over items, resampled within each dataset
\citep{koehn2004significance}, with 2,000 resamples. Each test compares the description sets two runs produced, one
run each, so $p$-values reflect the sampling of test items, not run-to-run variation of the optimizers. Fresh sets
re-test the same sets on new items \citep{recht2019imagenet}. All tests are exploratory (\S\ref{sec:intro}).

\section{Results}
\label{sec:results}

\begin{table}[t]
\centering\small
\caption{Accuracy (\%) on held-out sets, their Brier score (lower is better), and accuracy on fresh sets. ``--'': not
scored (fresh sets were scored only after a held-out pass; ReAPO's only fresh score is from the Banking77 batch).
$^a$MIPROv2 returned the one-line set unchanged on Banking77 and MASSIVE; its fresh score is the one-line score.
Bold: best in the row.}
\label{tab:acc}
\footnotesize\setlength{\tabcolsep}{3.2pt}
\begin{tabular}{llcccccccc}
\toprule
 & & Names & One-line & MIPROv2 & GEPA & Trace & TextGrad & FAPO & ReAPO \\
\midrule
MTOP & held-out & 84.9 & 89.2 & 89.3 & 90.6 & 91.6 & 92.2 & \textbf{93.3} & 93.2 \\
 & Brier & .219 & .164 & .164 & .131 & .121 & .117 & \textbf{.099} & .106 \\
 & fresh & -- & -- & 87.7 & 91.8 & 91.9 & 91.4 & \textbf{93.7} & -- \\
Banking77 & held-out & 79.9 & 84.7 & 84.7 & 85.2 & 86.0 & 86.0 & 84.7 & \textbf{87.3} \\
 & Brier & .306 & .233 & .233 & .226 & .221 & .218 & .233 & \textbf{.194} \\
 & fresh & -- & 84.5$^a$ & 84.5 & 84.3 & 84.1 & 84.7 & 84.5 & \textbf{87.2} \\
CLINC150 & held-out & 92.9 & 93.6 & 93.6 & 93.9 & 94.8 & 94.7 & \textbf{96.4} & \textbf{96.4} \\
 & Brier & .108 & .109 & .109 & .102 & .091 & .092 & .066 & \textbf{.061} \\
 & fresh & 92.1 & 93.3 & 93.3 & 93.9 & 94.5 & 94.4 & \textbf{94.9} & -- \\
MASSIVE & held-out & 81.0 & 84.9 & 84.9 & 84.9 & 84.3 & 85.0 & 85.4 & \textbf{86.6} \\
 & Brier & .276 & .234 & .234 & .234 & .233 & .222 & .227 & \textbf{.204} \\
 & fresh & 79.8 & 84.7$^a$ & 84.7 & 84.7 & 84.6 & 85.1 & \textbf{85.3} & -- \\
MetaTool & held-out & 54.8 & 58.6 & 58.6 & 62.9 & 63.0 & 62.5 & 69.8 & \textbf{74.2} \\
 & Brier & .636 & .603 & .603 & .556 & .549 & .555 & .457 & \textbf{.394} \\
 & fresh & 52.9 & 58.0 & 58.0 & 61.2 & 64.6 & 61.1 & \textbf{69.1} & -- \\
\bottomrule
\end{tabular}
\end{table}

Table~\ref{tab:acc} lists every score. We ask, in turn, whether descriptions help at all (\S\ref{sec:desc}), which
optimizers improve them (\S\ref{sec:which}), why (\S\ref{sec:breadth}), and whether the gains hold on fresh items, on
other decision models and against more optimizers (\S\ref{sec:fresh}--\S\ref{sec:b77}).

\subsection{Describe the options; the instruction alone does little}
\label{sec:desc}

Going from bare names to one-line descriptions gains $+3.50$ points pooled over the five held-out sets ([2.60, 4.37];
334/158 discordant items, $p=1.5\times10^{-15}$), from $+0.7$ on CLINC150 to $+4.8$ on Banking77. Optimizing the
instruction alone, from that start, adds nothing: MIPROv2 kept the one-line set and the base instruction on four
datasets and changed only the instruction on MTOP, for $+0.02$ points pooled (14/13; Table~\ref{tab:tests}). The
instruction is one field among 60 to 199, and a general instruction cannot say what separates two specific options.

\subsection{Which optimizers improve the descriptions}
\label{sec:which}

\begin{figure}[t]
\centering
\includegraphics[width=\linewidth, alt={Six small forest plots, one per dataset and one pooled, of held-out accuracy
gain over the one-line descriptions with 95 percent confidence intervals, for ReAPO, FAPO, TextGrad, Trace, GEPA and
MIPROv2. Pooled: ReAPO plus 5.3, FAPO plus 3.7, TextGrad plus 1.9, Trace plus 1.7, GEPA plus 1.3, MIPROv2 0.0. On
MetaTool ReAPO gains about 15.6 and FAPO 11.2; elsewhere the gains are 0 to about 4.}]{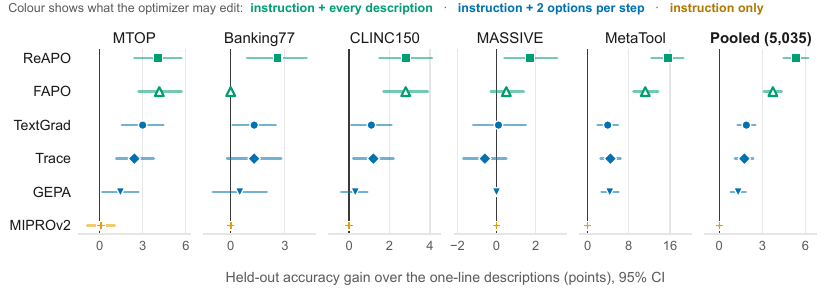}
\caption{\textbf{Gain over the shared start, per dataset and pooled} (held-out, Jev~1.14, paired-bootstrap 95\% CIs,
2,000 resamples). MIPROv2 returned the start unchanged on four datasets, and GEPA on MASSIVE.}
\label{fig:gain}
\end{figure}

\begin{table}[t]
\centering\small
\caption{Pooled paired tests against the one-line start, points [95\% CI] (discordant items optimizer-only /
start-only; exact two-sided McNemar, Holm over the six optimizers in each column). Held-out: five datasets, $n=5{,}035$.
Fresh: Banking77, CLINC150, MASSIVE and MetaTool ($n=4{,}000$); ReAPO has a fresh score on Banking77 only ($n=1{,}000$).}
\label{tab:tests}
\footnotesize\setlength{\tabcolsep}{3pt}
\begin{tabular}{lcccc}
\toprule
 & \multicolumn{2}{c}{Held-out} & \multicolumn{2}{c}{Fresh} \\
Optimizer & gain [CI] (disc.) & Holm $p$ & gain [CI] (disc.) & Holm $p$ \\
\midrule
ReAPO & $+5.34$ [4.47, 6.20] (390/121) & $3\times10^{-33}$ & $+2.70$ [1.20, 4.20] (43/16) & 0.0023 \\
FAPO & $+3.73$ [3.10, 4.35] (233/45) & $5\times10^{-31}$ & $+3.33$ [2.62, 4.05] (174/41) & $6\times10^{-20}$ \\
TextGrad & $+1.89$ [1.27, 2.52] (184/89) & $4\times10^{-8}$ & $+1.20$ [0.50, 1.90] (127/79) & 0.0030 \\
Trace & $+1.75$ [1.09, 2.36] (175/87) & $2\times10^{-7}$ & $+1.83$ [1.10, 2.68] (161/88) & $2\times10^{-5}$ \\
GEPA & $+1.31$ [0.79, 1.85] (123/57) & $2\times10^{-6}$ & $+0.90$ [0.35, 1.47] (81/45) & 0.0034 \\
MIPROv2 & $+0.02$ [$-0.18$, 0.22] (14/13) & 1.0 & $0.00$ (0/0) & 1.0 \\
\bottomrule
\end{tabular}
\end{table}

All five optimizers that may edit descriptions beat the start pooled over the five held-out sets
(Table~\ref{tab:tests}, Figure~\ref{fig:gain}). The two agentic optimizers lead: ReAPO gains $+5.34$ points and FAPO
$+3.73$, against $+1.31$ to $+1.89$ for GEPA, Trace and TextGrad. ReAPO beats each of the other five pooled (FAPO by
$+1.61$ [0.89, 2.30], 206/125, Holm $p=1.0\times10^{-5}$; GEPA, Trace and TextGrad by $+3.46$ to $+4.03$). Per dataset
the picture is less even. ReAPO is the best or tied best on four datasets and FAPO on MTOP (93.3 against 93.2). FAPO
returned the start unchanged on Banking77, and every optimizer gains less than a point on MASSIVE except ReAPO
($+1.7$). Brier scores follow accuracy: the lowest is ReAPO's or FAPO's on every dataset (Table~\ref{tab:acc}).

\textbf{Gains concentrate where options overlap.} On MetaTool, with 199 tools, many of them near duplicates, the
five optimizers that edit descriptions gain $+3.9$ to $+15.6$ points over the start; on the four intent datasets the best gain is $+4.2$ (FAPO, MTOP). The MetaTool example in Figure~\ref{fig:setup}D shows the mechanism: a one-line description written from
a name (\texttt{blockatlas}, read as a blockchain tool) contradicts what the labelled requests ask for (census
statistics), and an optimizer that reads the errors fixes both sides of the pair.

\subsection{Why: how many options an optimizer changes}
\label{sec:breadth}

\begin{table}[t]
\centering\small
\caption{Descriptions changed from the one-line start per run (options in brackets), and whether the run changed the
instruction ($^\ast$). Computed from each run's saved result.}
\label{tab:edits}
\footnotesize\setlength{\tabcolsep}{4pt}
\begin{tabular}{lcccccc}
\toprule
Dataset (options) & MIPROv2 & GEPA & Trace & TextGrad & FAPO & ReAPO \\
\midrule
MTOP (113) & 0$^\ast$ & 9 & 6$^\ast$ & 12$^\ast$ & 21 & 39$^\ast$ \\
Banking77 (77) & 0 & 4$^\ast$ & 10$^\ast$ & 10 & 0 & 43 \\
CLINC150 (150) & 0 & 2 & 9$^\ast$ & 20$^\ast$ & 19 & 39$^\ast$ \\
MASSIVE (60) & 0 & 0 & 2$^\ast$ & 12$^\ast$ & 6 & 41$^\ast$ \\
MetaTool (199) & 0 & 8$^\ast$ & 17$^\ast$ & 27$^\ast$ & 33$^\ast$ & 122$^\ast$ \\
\midrule
Mean share changed & 0\% & 3.7\% & 7.2\% & 14.1\% & 11.6\% & 49.2\% \\
\bottomrule
\end{tabular}
\end{table}

An optimizer can only fix the options it edits. ReAPO changed about half of all descriptions (49.2\% on average,
39--122 per run); the library optimizers changed 0--27 per run, 3.7--14.1\% on average, because each step may edit
two options and a run has 30 steps (Table~\ref{tab:edits}). Breadth is not the whole story, though: FAPO changed fewer
descriptions than TextGrad on average (11.6\% against 14.1\%) and gained twice as much, and ReAPO's broad rewrites of
Banking77 and MASSIVE (56\% and 68\% of options) gained $+2.6$ and $+1.7$ (Appendix~\ref{app:edits},
Figure~\ref{fig:edits}). What the agentic optimizers share is that they choose which options to rewrite and can change
many at once; the step-wise libraries, as configured here, spend most of their budget on a few options. The word limits cut them further, mostly through the instruction: 27 of GEPA's 150 proposals (18\%) were scored 0 (23 for an instruction over 150 words, 4 for a description over 30), and TextGrad and Trace had 102 and 201 field edits reverted (instruction length: 95 and 103; description length: 6 and 96; copied text: 1 and 2). In 23 of Trace's 150 steps no valid edit was left. Both agentic
optimizers also rewrote the instruction on some datasets (ReAPO on four, FAPO on MetaTool), often adding routing
conventions (``Questions about ingredients or cooking technique concern recipe information''; Appendix~\ref{app:examples}).

\subsection{Fresh test sets}
\label{sec:fresh}

Fresh sets were drawn after the runs and frozen before scoring. Pooled over Banking77, CLINC150, MASSIVE and MetaTool
($n=4{,}000$), every optimizer that edited descriptions still beats the start on fresh items, by $+0.90$ (GEPA) to
$+3.33$ points (FAPO; Table~\ref{tab:tests}); ReAPO's one fresh score, on Banking77, beats the start by $+2.70$.
Held-out and fresh accuracy differ by at most 1.9 points for any method and dataset (Figure~\ref{fig:fresh} in
Appendix~\ref{app:data}). The one-line start has no fresh score on MTOP, so MTOP is left out of the fresh tests.

\subsection{Transfer to other decision models}
\label{sec:transfer}

\begin{table}[t]
\centering\small
\caption{Jev-optimized sets scored unchanged on two other decision models (held-out, five datasets pooled,
$n=5{,}035$; refused items dropped pairwise). Gain over the one-line start, points [95\% CI] (discordant); exact
two-sided McNemar, Holm over three. Right: mean gain over names across the five datasets on Gemini (G), Perplexity (P) and Jev.}
\label{tab:transfer}
\footnotesize\setlength{\tabcolsep}{3pt}
\begin{tabular}{lccc}
\toprule
 & Gemini Decision 1 & pplx-decider-v1.3 & Over names: G / P / Jev \\
\midrule
One-line vs names & $+1.87$ [1.07, 2.64] & $-0.48$ [$-1.09$, 0.12] & 1.85 / $-0.48$ / 3.49 \\
TextGrad & $+1.09$ [0.40, 1.77] (181/126) & $+0.66$ [0.18, 1.11] (90/57) & 2.94 / 0.18 / 5.37 \\
FAPO & $+3.16$ [2.52, 3.79] (219/60) & $+2.32$ [1.85, 2.86] (151/34) & 5.0 / 1.86 / 7.22 \\
ReAPO & $+4.95$ [4.11, 5.80] (378/129) & $+3.14$ [2.46, 3.85] (253/95) & 6.8 / 2.68 / 8.84 \\
\bottomrule
\end{tabular}
\end{table}

A description set optimized on one decision model may encode that model's quirks. We scored the sets of three
optimizers named in the transfer protocol before any scoring (TextGrad, FAPO and ReAPO), the one-line start and the names, unchanged, on Gemini Decision~1 and on Perplexity's \texttt{pplx-decider-v1.3}, the newest decision model of
each vendor (Table~\ref{tab:transfer}, per dataset in Appendix~\ref{app:transfer}). All three optimized sets beat the
start on both models (Holm $p\le0.01$), in the same order as on Jev. On Gemini, ReAPO's set keeps 77\% of its mean
gain over names on Jev. Perplexity is a stronger reader of names: outside MetaTool it scores 91.6 to 97.8 with names
alone, the one-line start scores no higher than names pooled ($-0.48$), and most of every set's gain is on MetaTool (names 61.1, ReAPO's
set 75.0).

\subsection{Ten optimizers on Banking77}
\label{sec:b77}

On Banking77 we also ran ProTeGi \citep{pryzant2023protegi}, EvoPrompt-DE \citep{guo2024evoprompt}, SAMMO
\citep{schnabel2024sammo} and a 2026 configuration of GEPA, from the same start, data, rules and cap
(Appendix~\ref{app:fw}). On held-out items they score 84.7 to 85.8, against the start's 84.7; on fresh items 84.3 to
84.8, against 84.5. None beats the start on either set after Holm correction over the four (raw $p \ge 0.049$).
Of the ten optimizers run on Banking77, only ReAPO beats the start on fresh items by more than half a point
(87.2 against 84.5), and it also changed the most Banking77 descriptions (43 of 77). From a one-line start at 84.7, optimizers that change a few options, or evolve mainly the instruction, found little that carried over to new items.

\section{Discussion and limitations}
\label{sec:discussion}

\textbf{What a practitioner can take from this.} (i)~Describe every option; one sentence each gained $+3.5$ points
over names on Jev. (ii)~Optimize the descriptions, not only the instruction: instruction-only search added nothing
here. (iii)~Prefer an optimizer that can rewrite many options at once, or configure a step-wise library so that it
reaches the options that carry the errors; check how many descriptions a run actually changed. (iv)~Expect the
largest gains where many options overlap and the names are ambiguous (MetaTool), and small ones where a good
one-line start is already near the ceiling. (v)~Review accepted edits before they serve as documentation: optimized
descriptions describe how a benchmark labels requests, which can differ from what an option does (the new
\texttt{blockatlas} text describes census statistics, which is what its labelled requests ask for).

\textbf{Where descriptions did not help: LEDGAR.} On LEDGAR contract provisions, whose 100 labels are section headings,
78.5\% of inputs contain their label's own words, and names already do the work: held-out, names score 75.1, the
one-line descriptions 71.2 and every optimizer 69.6--72.5 (Appendix~\ref{app:ledgar}). We excluded LEDGAR after these
results were in; a reader should weigh it as part of the evidence. When the label is a heading the input already
names, a description has little to add.

\textbf{Limitations.}
\begin{itemize}
  \item \emph{Exploratory tests, one run each.} The runs were pre-registered as baselines for a method not reported
  here; the comparisons in this paper are new analyses of their saved scores. Each optimizer ran once per dataset, so
  run-to-run variance is not measured, and one optimizer LLM drove every method.
  \item \emph{Configuration.} We ran GEPA, TextGrad and Trace with two options editable per step and 30 steps;
  other settings would reach more options. MIPROv2 was run on the instruction only. ReAPO, as released, selects on
  training items and uses no validation set. The word limits rejected or reverted many of their edits, mostly instructions that grew past 150 words (\S\ref{sec:breadth}), so their ranking holds under this limit; a looser one might change it. Optimizer-LLM budgets differ by design (Table~\ref{tab:budget}); the
  dollars are notional and support no efficiency claim.
  \item \emph{Missing fresh scores.} Fresh sets were scored only where a pre-registered test needed them, so ReAPO has
  a fresh score on Banking77 only and the one-line start none on MTOP.
  \item \emph{Reuse.} Held-out sets were scored for many description sets in the larger study, so they also served
  for development; fresh sets are the clean test.
  \item \emph{Scope.} All optimization ran on one decision model; other models were tested by transfer only. All
  datasets are short, English, closed-set routing tasks without an out-of-scope class.
  \item \emph{Contamination.} MetaTool's queries were generated from its official tool descriptions, and paraphrases
  may cross its splits; the decision models may have seen these public benchmarks.
\end{itemize}

\textbf{Broader impact.} Better descriptions can reduce misrouted customer requests and wrong tool calls. They also
inherit the decision model's biases, and an edit that helps routing can misdescribe an option to the people who read
it. In shared tool registries, the same optimizers could be used to make one provider's tool win selections it should
not. We use public datasets under their licences and will release code and per-item scores. An LLM (Claude) assisted
with code and with editing this text; every number is checked by a script against the result files.

\section{Conclusion}
\label{sec:conclusion}

Decision models make the option descriptions the main thing a user can tune, and general prompt optimizers can tune
them once each description is exposed as a field, the model is wrapped as the metric, and feedback names the confused
options. Under a shared setup, optimizers that may rewrite many descriptions, here the agentic ReAPO and FAPO, gained
most, and instruction-only optimization gained nothing. The gains held on fresh items and on two other decision
models, and were largest where many options overlap. We release the adapters and the checklist so that others can run
these optimizers on their own decision tasks.

\bibliographystyle{plainnat}
\bibliography{refs}

\appendix

\section{Optimizer configuration}
\label{app:fw}
\textbf{Library optimizers.} GEPA, TextGrad, Trace/OptoPrime and MIPROv2 (library versions: \texttt{gepa} 0.1.4,
\texttt{textgrad} 0.1.8, \texttt{trace-opt} 0.1.3.8, \texttt{dspy} 3.5.0) ran through their official libraries with the shared
optimizer LLM, the one-line descriptions, 500 training and 300 validation items, 30 steps and the \$3 search cap. Our
code supplies only what each library asks for: the decision model as program and metric, the optimizer LLM, and the
text rules. Each step showed the optimizer the misrouted requests of a 20-request minibatch, with the chosen and
correct options, their descriptions and $p(\text{correct})$, and made editable the instruction and the $K=2$ options
with the most errors in it. GEPA treats each option as its own component, uses its default reflection template with
the rules added, and edits the instruction alone on every fourth proposal; everything else (Pareto candidate
selection, minibatch acceptance, full validation of accepted candidates, best candidate by validation score) is the
library's default. TextGrad holds the instruction and the selected options as \texttt{Variable}s; its forward pass
runs the decision model and returns the error report as the loss, \texttt{loss.backward} gives one textual gradient
per variable, and the rules are passed as optimizer constraints. Trace holds them as parameters. TextGrad and Trace
validate after every step and revert unless validation accuracy holds or rises. MIPROv2 optimized the instruction
only, zero-shot (10 candidates, 30 trials). Optimizer-LLM calls per run: GEPA 37--53, TextGrad 102--180, Trace
19--30, MIPROv2 41. Identical entries in Table~\ref{tab:acc} (MIPROv2 = one-line on Banking77, CLINC150, MASSIVE and
MetaTool; GEPA = one-line on MASSIVE; FAPO = one-line on Banking77) come from runs that kept the start.

\textbf{Agentic optimizers.} ReAPO ran its released code with Sonnet as the agent: a ReAct loop over its evaluation and
editing tools, five rounds (the Banking77 run logged three) of editing the instruction file and the file of all $K$
option lines, each scored on the 500 training items, keeping the best training round. Its optimizer budget was \$5 per
run (\$25 for the Banking77 run, from the second batch below). FAPO ran its released Claude Code orchestrator and its
step-attribution and variant-reviewer subagents on Sonnet. The decision request is FAPO's one-step pipeline, the
prompt artifact is one Markdown file per variant (an instruction section and all option lines), and FAPO's evaluation
runner is replaced by a call to our scorer. Variants are scored on the 500 training items and, if at least as good as
the best so far, on the 300 validation items; the best on validation is kept. The \$8 optimizer budget was not a hard
stop: the MASSIVE run spent \$9.78 (Table~\ref{tab:budget}).

\textbf{Second batch on Banking77.} From the one-line descriptions, with the same items, rules and cap: ProTeGi
(re-implemented: beam search planned for 9 rounds and stopped after round 6, beam 4, UCB selection), EvoPrompt-DE (\texttt{promptolution} 2.3.0;
population 10, 3 generations, fitness on 200 training items), SAMMO (beam search over sections, beam 4, 30 proposals)
and GEPA in a 2026 configuration (error-driven component selection; stopped after 4 iterations), plus the ReAPO and FAPO runs used in
Table~\ref{tab:acc}. Whole-document candidates were parsed strictly, and a candidate that broke a rule got one repair
request naming the violation. Held-out: ProTeGi 85.8, EvoPrompt 84.7, SAMMO 85.6, GEPA-2026 84.7; fresh: 84.3, 84.8,
84.6, 84.5 (start: 84.7 held-out, 84.5 fresh). Against the start: ProTeGi $+1.1$ held-out ($p=0.20$) and $-0.2$ fresh;
SAMMO $+0.9$ ($p=0.049$) and $+0.1$; EvoPrompt $0.0$ and $+0.3$; GEPA-2026 $0.0$ and $0.0$ (raw two-sided $p$; none
passes Holm over four). FAPO and GEPA-2026 kept the one-line descriptions.

\section{Edit counts and spend}
\label{app:edits}

\begin{figure}[h]
\centering
\includegraphics[width=\linewidth, alt={Left: scatter of 30 runs, share of descriptions changed against held-out gain
over the one-line start. Runs that changed nothing gain nothing. ReAPO changes 26 to 68 percent of options and gains
1.7 to 15.6 points; FAPO changes 0 to 19 percent and gains 0 to 11.2; the library optimizers change at most 20
percent and gain at most 4.4. The two largest gains are on MetaTool. Right: means over five datasets: ReAPO 49
percent changed and 5.3 points, FAPO 12 percent and 3.7, TextGrad 14 percent and 1.9, Trace 7 percent and 1.7, GEPA 4
percent and 1.3, MIPROv2 0 and 0.}]{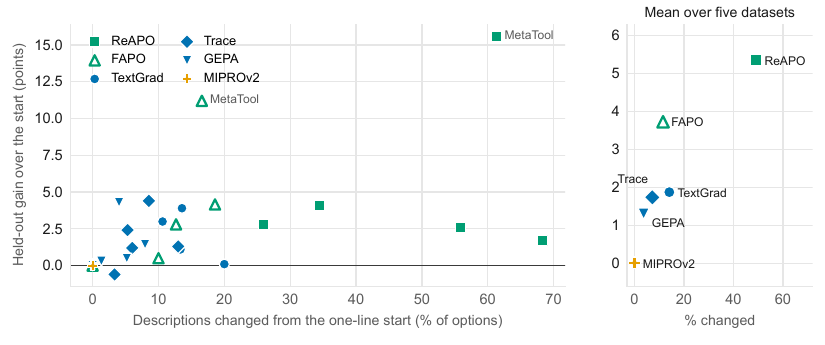}
\caption{\textbf{Share of descriptions changed against held-out gain over the start}, one point per run (left) and
the mean over the five datasets (right). Runs that change no description gain nothing; beyond that, breadth alone
does not order the runs.}
\label{fig:edits}
\end{figure}

\begin{table}[h]
\centering\small
\caption{What each optimizer sees, edits and spends per run (Jev search dollars and optimizer-LLM dollars; held-out
and fresh scoring excluded). All optimizers call the optimizer LLM through headless Claude Code, which adds a fixed
overhead per call, so the dollars are notional and support no efficiency claim. ReAPO does not use the validation
items.}
\label{tab:budget}
\footnotesize\setlength{\tabcolsep}{3pt}
\begin{tabular}{lccccc}
\toprule
Method & Training & Validation & Optimizer budget & Jev \$ & LLM \$ \\
\midrule
MIPROv2 & 500 & 300 & none set (41 calls) & 0.08--0.23 & 3.37--5.32 \\
GEPA & 500 & 300 & none set (37--53 calls) & 0.73--2.10 & 0.93--5.95 \\
TextGrad & 500 & 300 & none set (102--180 calls) & 0.95--2.75 & 6.87--10.46 \\
Trace & 500 & 300 & none set (19--30 calls) & 0.77--2.00 & 1.63--2.81 \\
ReAPO & 500 & -- & \$5 (\$25 on Banking77) & 0.18--0.71 & 0.52--1.30 \\
FAPO & 500 & 300 & \$8 & 0.71--2.92 & 3.46--9.78 \\
\bottomrule
\end{tabular}
\end{table}

\section{Data and splits}
\label{app:data}
MetaTool ships no split, so its unique queries were permuted once into validation, test and training parts; the
optimization pool is drawn from the validation part. Every MetaTool request is scored against all 199 tools. Even with
the best descriptions, the gold tool is often not among the model's top few (Table~\ref{tab:mttopk}): many tools
overlap, and some requests (one is a single word of assent) do not identify a tool at all. Each dataset is de-duplicated
and split once; fresh sets were drawn disjoint from every other split and frozen before any scoring. CLINC150 uses the
150 in-scope intents only. Inputs have a median of 6 words on MASSIVE and 18 on MetaTool.

\begin{table}[h]
\centering\small
\caption{Datasets. Held-out sets have 1,000 items (MTOP 1,035); fresh sets have 1,000.}
\label{tab:data}
\begin{tabular}{lrl}
\toprule
Dataset & Options & Inputs \\
\midrule
MTOP (English) & 113 & short requests \\
Banking77 & 77 & banking queries \\
CLINC150 (in-scope) & 150 & short requests \\
MASSIVE en-US & 60 & voice requests, median 6 words \\
MetaTool & 199 & assistant requests, median 18 words \\
\bottomrule
\end{tabular}
\end{table}

\begin{table}[h]
\centering\small
\caption{MetaTool held-out: share of requests (\%) whose gold tool is among Jev's 5 or 10 most probable of all 199
tools. Computed from the stored probabilities; Jev rounds probabilities to 0.01, so many tools tie at zero and ties
are broken arbitrarily; assuming the gold tool loses every tie lowers each value by at most 1.1 points. Re-Invoke
\citep{chen2024reinvoke} ranks all 199 tools by retrieval, with MetaTool's official descriptions.}
\label{tab:mttopk}
\begin{tabular}{lcc}
\toprule
Descriptions & Top-5 & Top-10 \\
\midrule
Names & 77.4 & 83.5 \\
One-line descriptions & 78.0 & 82.3 \\
GEPA & 79.8 & 82.9 \\
TextGrad & 81.8 & 85.2 \\
FAPO & 86.6 & 88.2 \\
ReAPO & 90.4 & 91.5 \\
\bottomrule
\end{tabular}
\end{table}

\begin{figure}[h]
\centering
\includegraphics[width=\linewidth, alt={Five dot-plot panels, one per dataset, with one row per method (names,
one-line, MIPROv2, GEPA, Trace, TextGrad, FAPO, ReAPO). Filled dots are held-out accuracy and hollow dots fresh
accuracy; where both exist they lie within about two points of each other. ReAPO has a fresh score only on
Banking77.}]{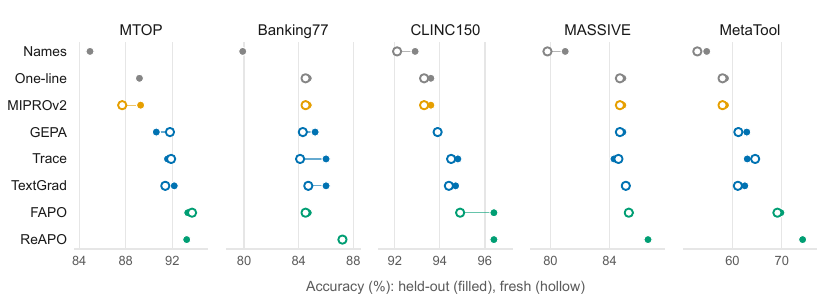}
\caption{Held-out (filled) and fresh (hollow) accuracy per method. Fresh sets were drawn disjoint and frozen before
scoring, and scored only after a held-out pass. On Banking77 and MASSIVE the one-line fresh score is MIPROv2's, whose
set is identical.}
\label{fig:fresh}
\end{figure}

\textbf{Log-loss.} We report Brier rather than log-loss because log-loss is dominated by a few confident errors
\citep{gneiting2007scoring}: on CLINC150 the one-line descriptions raise log-loss over names (0.641 against 0.467)
while barely changing accuracy.

\section{Transfer, per dataset}
\label{app:transfer}

\begin{table}[h]
\centering\small
\caption{Held-out accuracy (\%) of Jev-optimized sets scored unchanged on Gemini Decision~1 and
\texttt{pplx-decider-v1.3}.}
\label{tab:transferds}
\footnotesize\setlength{\tabcolsep}{3.5pt}
\begin{tabular}{lccccc|ccccc}
\toprule
 & \multicolumn{5}{c|}{Gemini Decision 1} & \multicolumn{5}{c}{pplx-decider-v1.3} \\
Dataset & Names & One-line & TextGrad & FAPO & ReAPO & Names & One-line & TextGrad & FAPO & ReAPO \\
\midrule
MTOP & 85.3 & 90.0 & 91.7 & 93.6 & 93.8 & 96.3 & 96.5 & 96.1 & 96.8 & 96.7 \\
Banking77 & 80.7 & 84.5 & 85.4 & 84.5 & 87.3 & 92.3 & 91.6 & 91.7 & 91.6 & 91.6 \\
CLINC150 & 93.8 & 92.7 & 92.7 & 94.7 & 94.9 & 97.8 & 96.2 & 96.3 & 97.9 & 97.8 \\
MASSIVE & 85.3 & 86.2 & 86.1 & 85.8 & 87.9 & 91.6 & 91.5 & 91.0 & 91.4 & 91.4 \\
MetaTool & 59.1 & 60.1 & 63.0 & 70.6 & 74.3 & 61.1 & 60.9 & 64.9 & 70.7 & 75.0 \\
\bottomrule
\end{tabular}
\end{table}

\section{MASSIVE cross-lingual transfer}
\label{app:massive}
English-optimized sets scored on Swahili (sw-KE) and Amharic (am-ET) MASSIVE inputs: Swahili, names 59.2, one-line
63.9, the library optimizers 63.6--64.2; Amharic, names 70.8, one-line 73.9, the library optimizers 73.4--75.0. The
descriptions carry over to other languages about as well as the one-line start does.

\section{Excluded dataset: LEDGAR}
\label{app:ledgar}
LEDGAR (LexGLUE) has 100 contract-provision types whose labels are section headings. Inputs have a median of 84 words
(90th percentile 233). Held-out: names 75.1, one-line 71.2, the optimizers 69.6--72.5. It is the only dataset where
the one-line descriptions start below names. We dropped it after these results.

\section{Before and after: real edits}
\label{app:examples}
\textbf{MetaTool, ReAPO} (Figure~\ref{fig:setup}D).
\begin{itemize}
  \item \emph{FinanceTool}, before: ``Financial market data, stocks, and investment information.'' After: ``Stocks,
  markets, cryptocurrencies, NFT collections, market value, rankings, and finance news.''
  \item \emph{blockatlas}, before: ``Requests for blockchain or cryptocurrency data and on-chain information.'' After:
  ``Demographic, census, and population statistics for countries, states, or cities.''
\end{itemize}
\textbf{MTOP, ReAPO: \texttt{get stories news} vs \texttt{question news}} (8 held-out requests fixed, none broken).
\begin{itemize}
  \item \emph{get stories news}, before: ``The user asks the assistant to read out news headlines or stories on a
  topic, place, or day.'' After: ``News reports: headlines, breaking news, updates, details about an incident or
  person's news, or watching a live television news network.''
  \item \emph{question news}, before: ``The user asks the assistant a factual question about current events,
  announcements, or results in the news.'' After: ``A pointed question about facts of events: who, how many, whether
  more incidents happened, or results.''
\end{itemize}
ReAPO's MTOP run also replaced the instruction with a 73-word version that states routing conventions, for example
``Questions about ingredients or cooking technique concern recipe information.''

\section{Release and reproducibility}
\label{app:repro}
\textbf{Release} (\coderepo). Adapters for the ten optimizers, with pinned library versions or upstream commits (ReAPO's and FAPO's
code is referenced at a pinned commit, not included; ProTeGi is re-implemented); the scorer, which
builds decision requests, shuffles option order per item, caches identical requests and enforces the search cap; the
rule checker; the split files (item ids, gold labels and seeds) and a script that rebuilds the item texts from the
public datasets at pinned revisions, checked against stored hashes; the one-line descriptions; every final description
set; every per-item score file (held-out, fresh, transfer) for the five main datasets (LEDGAR, Appendix~\ref{app:ledgar},
is not included); and the scripts for the tables and figures. Each adapter runs in a dry-run mode with a random scorer
and a stub writer; for ReAPO and FAPO the dry run covers the adapter, the scorer and the generated project, not the
Claude Code loop.

\textbf{Freezes and deviations.} Each run's specification, item lists and starting set were written and hashed before
its first scoring call; fresh sets were drawn once and frozen before any fresh scoring. (i)~TextGrad, Trace and MIPROv2
were at first not scored on MetaTool held-out; a later protocol scored them, and every table uses those scores.
(ii)~ReAPO's Banking77 run, from the second batch, had a \$25 optimizer budget instead of \$5. (iii)~Jev~1.14 is
pinned to one version on OpenRouter with fallbacks disabled; option texts are sent as \texttt{name: description} under
neutral keys.

\end{document}